\documentclass[11pt,letterpaper]{article}

\usepackage[left=1.2in,right=1.2in,top=1in,bottom=1in,headheight=17pt,headsep=14pt]{geometry}
\usepackage{amsmath,amssymb}
\usepackage{newtxtext,newtxmath}
\usepackage[hyphens]{url}
\usepackage{graphicx}
\usepackage{booktabs}
\usepackage{float}
\usepackage{multirow}
\usepackage{tabularx}
\usepackage{algorithm}
\usepackage{algorithmic}
\usepackage{listings}
\usepackage{xcolor}
\usepackage{microtype}
\usepackage{enumitem}
\usepackage{natbib}
\usepackage{caption}
\usepackage{titlesec}
\usepackage{tikz}
\usepackage{fancyhdr}
\usetikzlibrary{arrows.meta,positioning,fit,backgrounds,calc}
\usepackage[colorlinks=true,allcolors=blue!55!black,hypertexnames=false]{hyperref}
\hypersetup{
  pdftitle={PandaProbe: Agents That Learn from Mistakes by Revising Their Own Rules},
  pdfauthor={Sina Tayebati; PandaProbe},
  pdfsubject={An open-source platform for tracing, evaluating, and improving AI agents},
  pdfkeywords={PandaProbe, AI agents, tracing, evaluation, reflection, reliability}
}

\titleformat{\section}{\large\bfseries}{\thesection}{0.75em}{}
\titleformat{\subsection}{\fontsize{11}{13}\selectfont\bfseries}{\thesubsection}{0.75em}{}
\definecolor{codebg}{RGB}{246,248,250}
\lstdefinestyle{pandacode}{
  backgroundcolor=\color{codebg},
  basicstyle=\ttfamily\scriptsize,
  breaklines=true,
  columns=fullflexible,
  frame=single,
  framerule=0.25pt,
  showstringspaces=false,
  tabsize=4
}
\newcommand{\passk}{\mathrm{pass}^{k}}
\newcommand{\passone}{\mathrm{pass@}1}

\newcommand{\pplogo}{%
  \raisebox{-0.16\height}{%
    \includegraphics[height=\dimexpr2.1\fontcharht\font`P\relax]{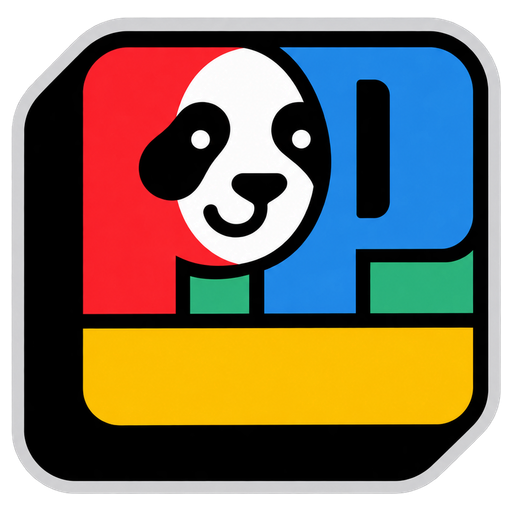}}%
}
\newcommand{\shorttitle}{PandaProbe}
\newcommand{\reportkind}{Technical Report}

\title{PandaProbe: Agents That Learn from Mistakes by Revising Their Own Rules}
\author{
  Sina Tayebati\\
  \small PandaProbe
}
\date{}

\begin{document}

% Ruled title block: heavy rule, small-caps title with the logo, heavy rule,
% then the report kind, the author, and the affiliation.
\begingroup
\renewcommand{\thefootnote}{\fnsymbol{footnote}}
\begin{center}
  \rule{\textwidth}{1.1pt}\\[0.62em]
  {\LARGE\scshape \pplogo\hspace{0.36em}PandaProbe:
   Agents That Learn from Mistakes by Revising Their Own Rules\par}
  \vspace{0.58em}
  \rule{\textwidth}{1.1pt}\\[0.85em]
  {\normalsize\scshape \reportkind}\\[1.0em]
  {\normalsize Sina Tayebati\footnotemark[1]}\\[0.25em]
  {\small PandaProbe}
\end{center}
\footnotetext[1]{Correspondence: \href{mailto:sina@pandaprobe.com}{sina@pandaprobe.com}. PandaProbe is a product of Chirpz AI Inc.}
\endgroup
\thispagestyle{plain}
\vspace{0.6em}

\begin{abstract}
\noindent
As frontier models grow more capable, AI agents carry out longer workflows, use a wider range of tools, and read or modify critical data. In settings such as health care, defense, and finance, a single wrong action can be costly, and interactions across steps can produce failures that developers did not anticipate. We present PandaProbe, an open-source platform that combines tracing, evaluation, and reflection to help agents learn from such failures. The platform records each execution as a trace and evaluates it. When an evaluation flags a failure, the PandaProbe SDK returns the evidence to the same agent, which can examine its actions and propose a revision to its operating rules. The agent cannot approve its own revisions. A revision reaches later executions only after validation, which compares verified outcomes from matched executions with and without the change or, through forward validation, how often subsequent sessions are flagged. Accepted rules remain available for retrieval and can themselves be revised when new failures expose their limits, so the agent refines its guidance across sessions without retraining the underlying model. We compare a baseline agent with the same agent using PandaProbe across four open-weight models, all three $\tau^2$-bench domains, and a 10-task Terminal-Bench sample, with four trials per task, relying primarily on forward validation to preserve each benchmark's original setup. In all 16 paired comparisons, PandaProbe achieved a higher mean benchmark score than the baseline and solved a larger fraction of tasks on all four trials ($\mathrm{pass}^{4}$). First-trial success improved in eight comparisons. On $\tau^2$-bench retail, Kimi K2.5's $\mathrm{pass}^{4}$ rose from 7.9\% to 21.1\%. On the Terminal-Bench sample, GPT-OSS 20B's mean score rose from 0.2360 to 0.3148, a 33.4\% relative gain. These gains came with $2.81\times$ the baseline's reported model spend and a median $7.22\times$ increase in time per trial.
\end{abstract}

\section{Introduction}
\label{sec:intro}

AI agents carry out tasks through sequences of model calls, tool invocations, and changes to external state, so an early error can shape every decision that follows. Consider a customer-service agent asked to change a flight reservation. If it selects the wrong reservation from the user's account, it can still execute every subsequent step correctly: each tool call succeeds, and the wrong booking is modified. We return to this reservation example throughout the report. In clinical, financial, and defense workflows, errors of this kind can have consequences beyond the immediate response. Building reliable agents therefore requires three capabilities: locating where an execution went wrong, giving the agent a way to carry that experience into future tasks, and testing whether a proposed correction preserves behavior that already works.

PandaProbe provides these capabilities through three connected layers, \emph{Trace $\rightarrow$ Evaluate $\rightarrow$ Reflect} (Figure~\ref{fig:platform}). Trace records the model calls, tool arguments, and outputs that make up an execution. Evaluate scores the recorded behavior against criteria such as task completion and tool-use correctness. When an evaluation flags a failure, Reflect returns the evidence to the same agent, which can examine its actions and propose a revision to its operating rules. Accepted rules persist across sessions. The agent can retrieve them on later tasks and revise them again when new failures expose their limits. We refer to this cycle as recursive self-improvement: what improves is the guidance the agent consults, not the weights of its underlying model.

Reflection and self-critique help an agent revise an answer or reuse feedback from an earlier attempt \citep{shinn2023reflexion,madaan2023selfrefine,gou2024critic}. PandaProbe addresses a further question: when should a lesson drawn from one execution become guidance for future executions? In the reservation example, an evaluator might flag the identifier passed to the modification tool, and the agent might propose a rule requiring it to match the reservation to the user's request before making a change. The agent proposes this rule but cannot approve it. The SDK compares matched executions under the current and revised rules, and an application-supplied verifier inspects the resulting reservation records to determine whether the intended change occurred and whether cases the agent previously handled correctly still succeed. The evaluation directs the agent's attention to a possible error, and independently verified outcomes determine whether the revision persists. The process requires neither weight updates nor access to model internals.

Two open-source components implement this design \citep{tayebati2026pandaprobe}. The Python and TypeScript SDKs instrument the application's existing agent and coordinate reflection and validation, while the application retains control of its prompts, tools, and execution environment. The PandaProbe platform stores traces, runs evaluations, and exposes executions and scores through its API. Trace identifiers link each score to the execution that produced it, which lets the SDK return the relevant evidence to the agent. Both components are available as open-source repositories: the \href{https://github.com/chirpz-ai/pandaprobe}{PandaProbe platform repository} under the AGPL-3.0 license and the \href{https://github.com/chirpz-ai/pandaprobe-sdk}{PandaProbe SDK repository} under the MIT license.

We evaluate this loop for consistency as well as success. Variation in model sampling, user responses, and tool state can produce different outcomes across trials of the same task. We use $\passone$ for the fraction of tasks solved on the first trial and $\passk$ for the fraction solved on every one of $k$ trials. A task that succeeds on the first trial and fails on a later one contributes to $\passone$ but not to $\passk$. For an agent that learns from experience, the two measures answer different questions: whether it can complete a task, and whether it does so reliably.

Section~\ref{sec:related} situates PandaProbe within prior work on failure detection, learning from experience, and validation of persistent guidance. Section~\ref{sec:platform} describes how the SDK and the platform implement the three layers. Section~\ref{sec:reflect} follows a proposed revision from failure detection through validation and reuse. Sections~\ref{sec:setup} and~\ref{sec:results} compare a baseline agent with the same agent using PandaProbe SDK \texttt{v0.6.0} across four open-weight models, the three $\tau^2$-bench domains, and a 10-task Terminal-Bench sample. The study used forward validation as its primary method so that each benchmark's original setup remained intact. In all 16 paired comparisons, PandaProbe achieved a higher mean benchmark score and a higher $\mathrm{pass}^{4}$, and first-trial success improved in eight. These gains came with substantially higher model spend and elapsed time, which Section~\ref{sec:telemetry} quantifies.

\section{Background and Related Work}
\label{sec:related}

\paragraph{Detecting failures in execution traces.}
In a tool-using agent, the action that causes a failure may occur several turns before its consequences become visible. TRACER estimates trajectory-level risk by combining signals of repetition, tool-use incoherence, and uncertainty, giving greater weight to the few steps at which risk is highest \citep{tayebati2026tracer}. AgentRx addresses the related problem of failure attribution: given a failed execution, it checks constraints at each step and uses the resulting violations to locate where the trajectory went wrong \citep{barke2026agentrx}. The two methods answer complementary questions about an execution: how likely it is to fail, and which action warrants investigation. PandaProbe treats trace evaluation as the entry point for reflection rather than the final diagnosis. An evaluation flags an execution, and the agent then inspects the relevant actions to decide whether the underlying mistake calls for a change in its operating guidance.

\paragraph{Learning from experience across tasks.}
For a lesson from one execution to influence another, the agent needs a representation it can retain and reuse. ReasoningBank distills strategies from trajectories the agent judges successful or unsuccessful, then retrieves relevant strategies when the agent encounters a new task \citep{ouyang2025reasoningbank}. Test-Time Harness Evolution carries experience forward as executable code: it proposes changes to the agent's harness from unlabeled traces and uses a judge to select the version that initializes the next round of adaptation \citep{nie2026tthe}. PandaProbe stores operating guidance as versioned Markdown rules that the agent can search, consult, and revise across sessions. Persistence creates a maintenance problem. A rule can capture a useful lesson while depending on an assumption that later ceases to hold. \citet{akgul2026stale} show that previously useful skills can reduce task success or increase execution cost after an environment changes, and that checks drawn from earlier successful executions help identify which parts require revision. In PandaProbe, a later failure can reopen an accepted rule. The agent can revise or remove it, and that change passes through the same validation as a new rule.

\paragraph{Validating changes to persistent guidance.}
Even in a fixed environment, a revision that corrects one failure can disrupt behavior that already works. In our earlier study of a self-healing agent harness, 211 of the 383 proposals rejected through replay improved the case that triggered the revision while degrading a previously successful case \citep{tayebati2026selfhealing}. Falsification-Gated Self-Evolution addresses this problem by expressing a proposed lesson as a hypothesis with explicit conditions of use, then testing it on transfer cases, counterexamples, and archived regression cases before committing it to memory \citep{tang2026fgse}. PandaProbe likewise separates the agent's proposal from the decision to accept it. The SDK compares the accepted and proposed rules on matched executions, through paired replay or matched live trials, and an application-supplied verifier judges the outcomes. Acceptance requires at least one protected case that the agent already handles correctly, and any revision that turns a successful control into a failure is rejected. Our benchmark study could not supply matched executions without altering the benchmarks. Section~\ref{sec:validate} describes the forward-evidence gate it used instead and why that gate supports a weaker inference than a matched comparison.

\paragraph{Measuring reliability across repeated executions.}
Validation asks whether a particular revision meets the application's criteria on the cases tested. Evaluating the system as a whole requires a separate measure of how consistently the agent completes tasks as its guidance evolves. The original $\tau$-bench introduced $\passk$, the fraction of tasks an agent solves on every one of $k$ trials \citep{yao2024taubench}. We report it alongside first-trial success and mean benchmark score in two settings. The airline, retail, and telecom domains of $\tau^2$-bench exercise tool use in conversation with a simulated user, and in telecom both the user and the agent can act on the shared environment \citep{barres2025tau}. Terminal-Bench evaluates agents on tasks performed in a command-line environment \citep{merrill2026terminal}. With four trials per task, these benchmarks let us measure both the quality of an average run and how often the agent delivers the correct outcome on every attempt.

\section{PandaProbe Overview}
\label{sec:platform}

PandaProbe connects what an agent did in one execution to what it can use in the next. Its three layers follow that progression. \emph{Trace} records the model calls, tool invocations, and other steps behind an outcome. \emph{Evaluate} scores the recorded behavior against criteria such as task completion and tool-use correctness. When a score indicates a failure, \emph{Reflect} gives the same agent an opportunity to examine the evidence and propose a change to its operating rules, and validation determines whether that change reaches future executions.

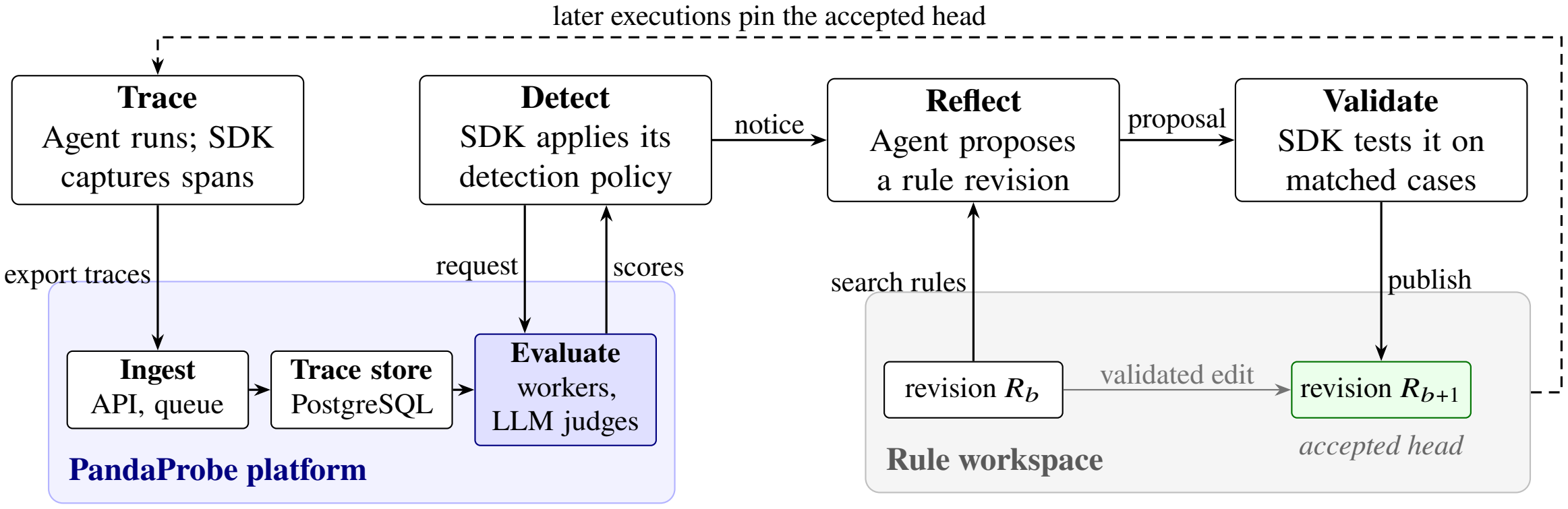
\begin{figure}[htbp]
\centering
\begin{tikzpicture}[
  >={Stealth[length=1.6mm]},
  box/.style={draw, rounded corners=2pt, align=center, text width=2.65cm,
              minimum height=1.15cm, inner sep=3pt, fill=white, font=\footnotesize},
  chip/.style={draw, rounded corners=1.5pt, align=center, inner sep=2.5pt,
               fill=white, font=\scriptsize, minimum height=0.55cm},
  flow/.style={->, semithick},
  pin/.style={->, semithick, densely dashed},
  labeltext/.style={font=\scriptsize, inner sep=1.5pt},
  note/.style={font=\scriptsize\itshape, text=black!60, inner sep=1pt},
  title/.style={font=\footnotesize\bfseries, inner sep=0pt}
]
% ---------------- Host application and SDK: the loop around one execution ----------------
\node[box] (trace)    at (0,0)  {\textbf{Trace}\\Agent runs; SDK\\captures spans};
\node[box] (detect)   at (4,0)  {\textbf{Detect}\\SDK applies its\\detection policy};
\node[box] (reflect)  at (8,0)  {\textbf{Reflect}\\Agent proposes\\a rule revision};
\node[box] (validate) at (12,0) {\textbf{Validate}\\SDK tests it on\\matched cases};

\draw[flow] (detect)  -- node[labeltext,above]{notice} (reflect);
\draw[flow] (reflect) -- node[labeltext,above]{proposal} (validate);

% ---------------- PandaProbe platform ----------------
\node[chip, text width=1.6cm] (ingest) at (0,-2.45)   {\textbf{Ingest}\\API, queue};
\node[chip, text width=1.6cm] (store)  at (2,-2.45)   {\textbf{Trace store}\\PostgreSQL};
\node[chip, text width=1.6cm, fill=blue!12, draw=blue!50!black] (eval) at (4,-2.45)
  {\textbf{Evaluate}\\workers, LLM judges};
\draw[flow] (ingest) -- (store);
\draw[flow] (store)  -- (eval);

% ---------------- Rule workspace (host side) ----------------
\node[chip, minimum width=1.75cm] (rb)  at (8,-2.45)  {revision $R_b$};
\node[chip, minimum width=1.75cm, fill=green!8, draw=green!45!black] (rb1) at (12,-2.45) {revision $R_{b+1}$};
\draw[->, thin, black!55] (rb) -- node[labeltext,above]{validated edit} (rb1);
\node[note, below=1.2mm of rb1] {accepted head};

% ---------------- Containers ----------------
\coordinate (pTop) at ([yshift=5mm]store.north);
\coordinate (pBot) at ([yshift=-5.5mm]store.south);
\coordinate (wTop) at ([yshift=5mm]rb.north);
\coordinate (wBot) at ([yshift=-5.5mm]rb.south);
\coordinate (wRight) at ([xshift=4mm]rb1.east);
\begin{scope}[on background layer]
  \node[fill=blue!5, draw=blue!30, rounded corners=4pt, inner sep=5pt,
        fit=(ingest)(store)(eval)(pTop)(pBot)] (plat) {};
  \node[fill=black!4, draw=black!25, rounded corners=4pt, inner sep=5pt,
        fit=(rb)(rb1)(wTop)(wBot)(wRight)] (ws) {};
\end{scope}
\node[title, text=blue!50!black, anchor=south west] at ([xshift=2mm,yshift=1.6mm]plat.south west) {PandaProbe platform};
\node[title, text=black!65, anchor=south west] at ([xshift=2mm,yshift=1.6mm]ws.south west) {Rule workspace};

% ---------------- Between the SDK and the platform ----------------
\draw[flow] (trace.south) -- node[labeltext,left]{export traces} (ingest.north);
\draw[flow] ([xshift=-4mm]detect.south) -- node[labeltext,left]{request} ([xshift=-4mm]eval.north);
\draw[flow] ([xshift=4mm]eval.north) -- node[labeltext,right]{scores} ([xshift=4mm]detect.south);

% ---------------- Between the SDK and the rule workspace ----------------
\draw[flow] (rb.north) -- node[labeltext,left]{search rules} (reflect.south);
\draw[flow] (validate.south) -- node[labeltext,right]{publish} (rb1.north);

% ---------------- Recursion: later executions start from the accepted head ----------------
\draw[pin] (ws.east) -- ++(0.3,0) |- ([yshift=4mm]validate.north) -|
  node[labeltext,above,pos=0.25]{later executions pin the accepted head} (trace.north);
\end{tikzpicture}
\caption{\textbf{Execution and feedback in PandaProbe.} The top row runs in the host application. The SDK exports the agent's traces to the PandaProbe platform, which ingests, stores, and evaluates them, and applies its detection policy to the returned scores. When it detects a failure, it sends a notice to the same agent, which can search the accepted rules and propose a revision but cannot approve it. The SDK tests the proposal on matched cases whose outcomes the host verifies, and publishes an accepted revision as the new head of the rule workspace. Later executions start from that head.}
\label{fig:platform}
\end{figure}

Figure~\ref{fig:platform} shows where each layer runs. The Python or TypeScript SDK runs inside the host application alongside the agent, where it can observe model and tool calls and attribute feedback to the execution that produced it. The PandaProbe platform stores the exported traces and evaluates them. Reflection and validation remain in the host application: the agent proposes revisions there, the SDK validates them, and accepted revisions are written to a local rule workspace that later executions read. This division gives the application durable storage and evaluation without surrendering control of its prompts, tools, or execution environment.

\subsection{Trace collection and storage}

A tool can return success even when the agent has acted on the wrong object. In the reservation example from Section~\ref{sec:intro}, the update completes exactly as the agent requested, but the reservation identifier differs from the one the user intended. To investigate the failure, a developer needs to see which identifier the agent received, which one it passed to the tool, and what the tool returned.

The SDK's provider and framework integrations capture these operations as \emph{spans}. Each span belongs to a trace and can record the inputs, outputs, timing, errors, and token usage visible to the integration. Parent identifiers preserve the nesting of operations, so a reader can locate a tool call within the agent invocation that issued it. A session identifier groups related traces when a conversation or workflow spans multiple invocations.

The SDK exports traces to the platform's API under the application's project. The API acknowledges each export and queues it for ingestion. A background worker then writes the trace and its spans to PostgreSQL. The same pipeline runs whether the platform is self-hosted or used as the managed cloud service: a FastAPI service receives exports, Redis queues ingestion and evaluation jobs, and Celery workers carry them out. Once stored, an execution is available for inspection through the API or dashboard and for scoring by an evaluation worker. Because ingestion is asynchronous, Reflect confirms that a trace is visible before requesting its evaluation.

\subsection{Evaluation of traces and sessions}

An evaluation run specifies which traces or sessions to examine and which metrics to apply, and a background worker computes each metric. Trace-level metrics assess a single execution. For example, \texttt{task\_completion} uses a two-stage LLM judge to determine whether the agent accomplished the user's objective, while \texttt{tool\_correctness} and \texttt{argument\_correctness} assess which tools the agent selected and what arguments it supplied. Session-level metrics draw on evidence from multiple traces. \texttt{agent\_reliability}, for instance, aggregates trace-level signals such as coherence, tool correctness, and loop detection to surface the worst-case failure risk across a session.

For each metric, the platform records the evaluation run, trace identifier, metric name, and computation status, along with the score and explanation when available. These links let a developer or the SDK follow a low argument-correctness score back to the tool call and inspect the value the agent supplied. Because most metrics come from model judges, a score is evidence about the agent's behavior rather than a verified outcome. A metric that fails to compute leaves a gap in that evidence, so Reflect checks that the required scores are usable before applying its detection policy.

\subsection{Reflection and validation in the host application}

Reflect runs in the host application and closes the loop that Trace and Evaluate open. It requests evaluations of each execution's traces, delivers a failure notice to the same agent when the scores satisfy its detection policy, and validates any rule revision the agent proposes before publishing it to the rule workspace that later executions read. Section~\ref{sec:reflect} follows this lifecycle in detail.

%%%%%%%%%%%%%%%%%%%%%%%%%%%%%%%%%%%%%%%%%%%%%%%%%%%%
\section{Reflect: From Failure to Validated Rule}
\label{sec:reflect}

Reflect gives an agent a way to learn from a failed execution by revising the guidance it consults on future tasks. The loop begins with a trace and ends with a decision about a proposed change. The PandaProbe platform evaluates the recorded execution, and the SDK uses the resulting scores to detect a failure and deliver the relevant evidence to the same agent. The agent can then inspect its actions and propose a rule revision. Before that revision becomes shared guidance, the SDK compares outcomes under the current and proposed rules on matched executions, using cases and a verifier supplied by the host application.

\begin{figure}[htbp]
\centering
\begin{tikzpicture}[
  >={Stealth[length=1.6mm]},
  box/.style={draw, rounded corners=2pt, align=center, text width=2.65cm,
              minimum height=1.15cm, inner sep=3pt, fill=white, font=\footnotesize},
  chip/.style={draw, rounded corners=1.5pt, align=center, inner sep=2.5pt,
               fill=white, font=\scriptsize, minimum height=0.55cm},
  flow/.style={->, semithick},
  pin/.style={->, semithick, densely dashed},
  labeltext/.style={font=\scriptsize, inner sep=1.5pt},
  note/.style={font=\scriptsize\itshape, text=black!60, inner sep=1pt},
  title/.style={font=\footnotesize\bfseries, inner sep=0pt}
]
% ---------------- One execution, from task to reflection checkpoint ----------------
\node[box] (exec)    at (0,0)    {\textbf{Execute}\\Agent runs from\\pinned rules $R_b$};
\node[box] (detect)  at (4.1,0)  {\textbf{Detect}\\Threshold, drop,\\or stall signal};
\node[box] (notify)  at (8.2,0)  {\textbf{Notify}\\Notice and evidence\\in \texttt{/inbox}};
\node[box] (reflect) at (12.3,0) {\textbf{Reflect}\\Same agent edits\\working \texttt{/rules}};

\node[chip, fill=blue!7, draw=blue!40] (scores) at (4.1,1.3) {PandaProbe platform scores};
\draw[flow] (scores) -- (detect);

\draw[flow] (exec)   -- node[labeltext,above]{trace IDs} (detect);
\draw[flow] (detect) -- node[labeltext,above]{signal} (notify);
\draw[flow] (notify) -- node[labeltext,above]{checkpoint} (reflect);

% ---------------- The SDK's rule workspace ----------------
\node[chip, minimum width=1.75cm] (rb)  at (-0.3,-2.75) {revision $R_b$};
\node[chip, minimum width=1.75cm, fill=green!8, draw=green!45!black] (rb1) at (2.25,-2.75) {revision $R_{b+1}$};
\draw[->, thin, black!55] (rb) -- (rb1);
\node[note, right=1.5mm of rb1] {head};

% ---------------- Validation on matched cases ----------------
\node[chip, text width=2.5cm] (ctrl) at (7.15,-2.42) {control: $R_b$};
\node[chip, text width=2.5cm] (cand) at (7.15,-3.08) {candidate: $R_b \oplus D_e$};
\node[box, text width=1.75cm, minimum height=1.2cm] (verify) at (10.0,-2.75)
  {\textbf{Verify}\\host checks\\outcomes};
\node[chip, minimum width=1.5cm, fill=green!8, draw=green!45!black] (acc) at (12.6,-2.12) {accepted};
\node[chip, minimum width=1.5cm] (pen) at (12.6,-2.75) {pending};
\node[chip, minimum width=1.5cm, fill=red!6, draw=red!45!black] (rej) at (12.6,-3.38) {rejected};

\draw[flow] (ctrl.east) -- (verify.west |- ctrl.east);
\draw[flow] (cand.east) -- (verify.west |- cand.east);
\draw[flow] (verify.east) -- ++(0.25,0) |- (acc.west);
\draw[flow] (verify.east) -- (pen.west);
\draw[flow] (verify.east) -- ++(0.25,0) |- (rej.west);

% ---------------- Containers ----------------
\coordinate (wsTop) at ([yshift=5mm]rb.north);
\coordinate (wsBot) at ([yshift=-6mm]rb.south);
\coordinate (wsRight) at ([xshift=7mm]rb1.east);
\coordinate (valTop) at ([yshift=5mm]acc.north);
\begin{scope}[on background layer]
  \node[fill=black!4, draw=black!25, rounded corners=4pt, inner sep=5pt,
        fit=(rb)(rb1)(wsTop)(wsBot)(wsRight)] (ws) {};
  \node[fill=blue!5, draw=blue!30, rounded corners=4pt, inner sep=5pt,
        fit=(ctrl)(cand)(verify)(acc)(rej)(valTop)] (val) {};
\end{scope}
\node[title, text=black!65, anchor=south west] at ([xshift=2mm,yshift=1.8mm]ws.south west) {Rule workspace};
\node[title, text=blue!50!black, anchor=north east] at ([xshift=-2mm,yshift=-1.8mm]val.north east) {Validate on matched cases};

% ---------------- Cross-row flows ----------------
\draw[flow] (reflect.south) -- ++(0,-0.36) -|
  node[labeltext,above,pos=0.22]{proposal $D_e=\operatorname{diff}(R_b,F_e)$} (ctrl.north);
\draw[pin] (rb.north) -- node[labeltext,left]{pin at entry} (rb.north |- exec.south);
\draw[pin] (rb1.north) -- node[labeltext,right]{next execution} ([xshift=9mm]exec.south);
\draw[flow] (acc.east) -- ++(0.2,0) |- ([yshift=-4mm]val.south) -|
  node[labeltext,below,pos=0.25]{publish immutable revision after lock and base check} (rb1.south);
\end{tikzpicture}
\caption{\textbf{Runtime reflection and rule validation in PandaProbe.} An execution pins the accepted revision $R_b$ at entry. The SDK retrieves platform scores for the execution's traces and, when its detection policy signals a failure, writes a notice and evidence to the agent's inbox. At the reflection checkpoint, the same agent edits a working copy of its rules through \texttt{reflect\_bash}, and the SDK records the difference as proposal $D_e$. Validation runs the control rules $R_b$ and the candidate rules $R_b \oplus D_e$ on matched cases, and the host verifies the outcomes. Only an accepted proposal is published, as a new immutable revision $R_{b+1}$, after the SDK confirms that $R_b$ is still the accepted head. Later executions pin the new head.}
\label{fig:overview}
\end{figure}
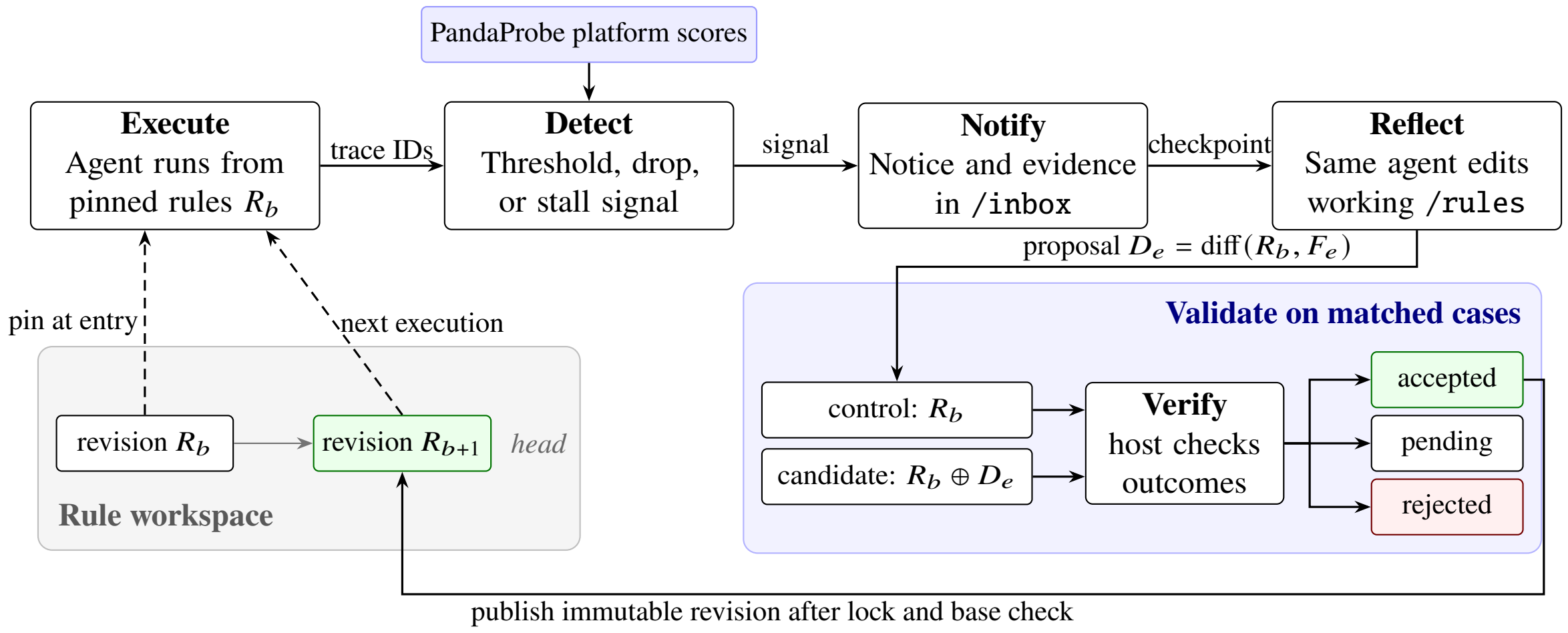

Figure~\ref{fig:overview} illustrates the four stages of the loop, \emph{Detect $\rightarrow$ Notify $\rightarrow$ Reflect $\rightarrow$ Validate}. Two kinds of evidence connect them. An evaluation score identifies an execution worth investigating. Independently verified task outcomes determine whether the agent's proposed response to that failure should persist.

\subsection{Execution identity and the reflection checkpoint}
\label{sec:barrier}

A \emph{session} $s$ groups related work, such as the turns of a customer conversation. An \emph{execution} $e$ identifies one invocation within that session, and every invocation, including a retry, receives its own execution identifier. At entry, the SDK pins the currently accepted rule revision $b$ and initializes the agent's working files from its rule set $R_b$. The invocation therefore has a stable starting point even if another execution publishes a revision while the task is in progress.

The application defines the boundary of the work to be evaluated. Existing tracing integrations record model and tool calls as usual, while Reflect captures the set of task trace identifiers $X_e$ within that boundary. For a streaming response, the boundary extends through consumption of the stream, so calls made while generating the response are attributed to the correct execution. Reflect uses these identifiers to request evaluations from the platform and to associate the resulting evidence with $e$.

A \emph{reflection checkpoint} is a bounded continuation of the application's agent after the task returns normally. When a failure notice is available, the agent receives the evidence for that execution, can search its existing guidance, and can propose a change. Depending on the framework, the adapter resumes the native session, reconstructs the relevant messages, or creates an invocation with the same agent configuration. Native adapters expose only the \texttt{reflect\_bash} tool during the checkpoint, and a custom agent loop enforces the same restriction in its tool dispatcher. In the reservation example, the agent can investigate the incorrect update without being able to issue another update during reflection.

The caller receives the original task result. The SDK records the checkpoint outcome separately, including whether it produced a proposal, found no change to make, or failed to complete. If the task raises an exception, the exception propagates, and any captured task traces can still be evaluated. Feedback that arrives after the invocation has returned requires an explicit continuation by the host. Export, evaluation, reflection, and validation each have their own completion state, so a caller can reach its wait deadline while the underlying operation continues.

\subsection{Failure detection and notification}
\label{sec:detect}

Reflect uses the SDK's platform client to retrieve traces, request evaluations, and poll the resulting runs. Because the platform persists traces asynchronously, Reflect first confirms that the selected task traces are visible. It then checks the result of each requested trace--metric pair. A usable observation requires a successful score from the expected evaluation run with a finite value in $[0,1]$. A missing, failed, or ambiguous measurement leaves the evidence incomplete and never counts as success. Traces generated during reflection and validation carry their own phase identifiers for inspection and cost accounting, and only task traces enter the failure detector.

For a primary metric $j$, let $m_j(x)$ denote the score for eligible task trace $x$. Reflect represents the execution by its lowest score for that metric,
\[
v_t = \min_{x \in X_e} m_j(x),
\]
where $t$ indexes observations for metric $j$ within session $s$. Taking the minimum lets one poorly scored trace trigger inspection even when other traces in the same invocation score well. The default primary metrics are \texttt{task\_completion} and \texttt{coherence}.

Let $\tau_j$ be the failure threshold, $d$ the minimum drop for a regression, and $g$ the minimum score range that indicates progress over a window $W_t$ of up to $w$ observations ending at $t$. The detector considers a failure signal only when $v_t < \tau_j$. It then applies the following tests in order and assigns the first that matches:
\begin{enumerate}[leftmargin=*]
\item \texttt{below\_threshold}: the application has marked the execution complete. A single score below $\tau_j$ is sufficient at this boundary.
\item \texttt{regression}: a preceding observation exists and $v_{t-1}-v_t \geq d$.
\item \texttt{stalled}: the window is full and its score range satisfies $\max(W_t)-\min(W_t) < g$.
\end{enumerate}
Completion means that the application has finished the unit of work it intended to evaluate. An intermediate step can therefore score below threshold without triggering a notice unless its history shows a regression or a stall. A score equal to the threshold does not trigger a signal. The SDK recognizes repeated observations of the same execution and applies a cooldown to repeated failure signals within a session.

When a signal survives these checks, the SDK creates a notice assigned to $e$. The notice identifies the session, execution, traces, and evaluation runs behind the finding. Its evidence lists the primary scores and explanations, followed by any available diagnostic results and relevant trace content. By default, follow-up diagnostics assess tool and argument correctness, and a failed diagnostic leaves the original finding intact. At the checkpoint, the agent can compare the evaluator's explanation with the observed inputs, tool calls, and outputs before deciding what to change. The explanation is evidence to investigate, not an instruction to follow.

Deterministic sampling, a per-execution trace limit, and a per-runtime concurrency limit bound evaluation work. An optional daily limit counts evaluation creation attempts across a shared workspace, including attempts whose outcome is uncertain. The SDK records each dispatch before sending the creation request and polls the run once its identifier is known. If the response is lost, the platform may already have created the run, so the SDK records \texttt{creation\_unknown} rather than issuing a duplicate request.

\subsection{Working rules, active memory, and proposals}
\label{sec:retrieval}

The agent inspects evidence and edits guidance through \texttt{reflect\_bash}, an embedded Bashkit interpreter operating on an execution-local filesystem. Table~\ref{tab:files} lists the files in this view. The inbox holds the evidence assigned to the current execution, and the rule directory holds a writable copy of the pinned revision. The authoritative workspace, including accepted revisions and validation records, remains outside the shell, so the agent cannot publish its own changes. The interpreter has no host filesystem mounts, inherited platform credentials, or network access, and it cannot launch arbitrary external programs.

\begin{table}[htbp]
\centering\small
\caption{Files available to the agent through \texttt{reflect\_bash}.}
\label{tab:files}
\begin{tabularx}{\linewidth}{@{}l l X@{}}
\toprule
Virtual path & Access & Purpose \\
\midrule
\path{/rules/**/*.md}         & Read/write & Search and revise working copies of rules. \\
\path{/context.md}            & Read/write & Maintain bounded notes for the current session. \\
\path{/inbox/notice.json}     & Read-only  & Inspect the failure signal assigned to this execution. \\
\path{/inbox/evidence.txt}    & Read-only  & Examine scores, explanations, and trace evidence. \\
\path{/decisions/status.json} & Read-only  & Inspect summaries of recent proposals and decisions. \\
\bottomrule
\end{tabularx}
\end{table}

Each rule is a Markdown file with a title, an explicit \texttt{Applies to:} line, and instructions for the agent. On a new task, the agent chooses which files to search and read. A reservation agent, for example, can search for rules governing changes to existing bookings and read the relevant guidance before choosing a reservation identifier. The SDK makes the accepted corpus available without inserting it into every prompt.

The agent can add, revise, move, or delete rule files during the task or at the reflection checkpoint. Let $F_e$ denote the working rule files when the SDK collects the edits. The SDK computes
\[
D_e = \operatorname{diff}(R_b,F_e)
\]
by relative path and records the resulting changes as one proposal against base $b$. Moving a rule produces a deletion at the old path and an addition at the new one. The SDK normalizes rule text, hashes its contents, and rejects exact duplicates of existing guidance or change sets. Rules with different wording can still overlap or conflict, which is one reason validation tests their effect on agent behavior rather than their text.

The shell bounds command size, interpreter steps, elapsed time, and output, and the checkpoint limits the number of additional tool calls. A cancelled or timed-out command, an interpreter error, or an invalid filesystem export restores the snapshot taken before the command. The SDK checks rule format only when it collects the edits, so the agent can compose a rule over several commands.

Active notes serve a shorter-lived purpose. At supported native checkpoints, the SDK places the nonempty contents of \path{/context.md} in a replaceable \texttt{<reflect\_active\_memory>} block. Notes can carry forward to another invocation in the same session at the same accepted revision when the agent has changed only its notes. Notes associated with pending rule edits stay with the originating execution. Each validation arm starts with fresh local memory, so notes from the proposing execution cannot leak the proposed lesson into the control. The framework continues to manage the agent's conversation history.

\begin{algorithm}[htbp]
\caption{From an agent execution to a rule proposal}
\label{alg:heal}
\begin{algorithmic}[1]
\STATE Pin accepted revision $b$ and initialize the working rules from $R_b$.
\STATE Run the agent within execution $e$ and capture its task trace identifiers $X_e$.
\STATE Collect task-time rule edits against $b$ and submit eligible traces for evaluation.
\IF{the task returns normally and a failure notice is available for $e$}
  \STATE Claim the checkpoint and restore the execution's working files and remaining output allowance.
  \STATE Continue the same agent with its assigned evidence and \texttt{reflect\_bash}.
  \STATE Collect any rule changes against $b$ and record the checkpoint outcome.
\ENDIF
\STATE Retain valid proposals for independent validation and return the original task result.
\end{algorithmic}
\end{algorithm}

\subsection{Independent validation and publication}
\label{sec:paired}

A proposal states what the agent wants to change. Validation tests what happens when the agent runs with that change. The SDK accepts evidence from two sources, and both feed the same decision policy. In \emph{paired replay}, the application supplies reproducible cases, a fresh environment for each execution, and an independent outcome verifier. In \emph{matched live trials}, which suit applications that cannot replay a case, the host assigns control and candidate executions explicitly as the corresponding live traffic arrives and records each pair with the same input, base revision, arm assignments, and independently verified outcomes. An unrelated later success never counts as a pair. In both cases, each case has a stable identifier, and at least one case is a protected success that the change must not break. The control arm receives the accepted rules $R_b$, and the candidate arm receives the same rules with the proposed edits, $R_b \oplus D_e$. Both arms receive fresh execution and session identifiers and fresh local memory, and their order varies deterministically by case identifier.

For replay, the host resets application state for each arm and grades the resulting state or output. In the reservation example, the verifier checks whether the requested reservation changed and whether the other reservations remained intact. It returns named scores, an explicit success flag, and supporting evidence. The SDK also checks that each execution saw only its assigned rule snapshot.

For case $i$ and metric $j$, define the paired difference
\[
\Delta_{ij}
  = m_{ij}^{\mathrm{candidate}} - m_{ij}^{\mathrm{control}}.
\]
Two quantities govern the decision: $\epsilon$, the largest permitted decrease on any measured case--metric pair, and $\eta$, the required mean improvement across non-protected case--metric pairs. The per-case check matters because an average gain can conceal the loss of a behavior the agent previously handled correctly. Algorithm~\ref{alg:validate} gives the order of assessment.

\begin{algorithm}[htbp]
\caption{Validation of a proposed revision against its accepted base $b$}
\label{alg:validate}
\begin{algorithmic}[1]
\STATE Require the configured minimum number of distinct paired cases, including at least one protected case.
\FORALL{cases $i$ in assessment order}
  \STATE Require base $b$, both assigned rule snapshots, and distinct, unused execution identifiers.
  \STATE Require matching metric sets covering all configured metrics, finite scores in $[0,1]$, and independently verified Boolean outcomes.
  \IF{case $i$ is protected and its control fails}
    \STATE \textbf{return} pending: the comparison lacks a successful protected control.
  \ENDIF
  \IF{the control succeeds and the candidate fails, or any $\Delta_{ij}<-\epsilon$}
    \STATE \textbf{return} rejected: the candidate introduces a regression.
  \ENDIF
\ENDFOR
\IF{non-protected differences exist and their mean is at least $\eta$}
  \STATE Accept for measured improvement, subject to the publication check.
\ELSIF{the revised rules occupy fewer UTF-8 bytes in total}
  \STATE Accept as maintenance within the tested tolerances, subject to the publication check.
\ELSE
  \STATE \textbf{return} pending: the evidence is insufficient to accept the change.
\ENDIF
\end{algorithmic}
\end{algorithm}

An unmet evidence requirement leaves the proposal pending rather than rejected. A successful control followed by an unsuccessful candidate is grounds for rejection on \emph{any} case, protected or not. The size-reduction criterion lets the agent consolidate or remove guidance once the outcome and regression checks pass, and the validator records that decision as maintenance rather than improvement. A claim of measured improvement requires the separate mean-gain criterion.

Before publishing, the validator acquires the workspace lock and confirms that $b$ is still the accepted revision. If another proposal has advanced it, the candidate remains pending until it is rebased and tested again, so a stale proposal cannot overwrite newer guidance. Otherwise, the SDK writes a complete immutable revision and atomically updates the reference that new executions pin. The verdict records the outcomes that justified publication on the supplied cases. Whether an agent later retrieves and applies a particular rule is a separate observation.

\subsection{SDK integration and operating defaults}
\label{sec:hyper}

The Python and TypeScript SDKs implement the same lifecycle. The host supplies its configured agent, tracing integration, validation cases, and outcome verifier. Reflect supplies the execution boundary, filesystem tool, detection policy, checkpoint, and validator. Table~\ref{tab:hyper} lists selected defaults, and Section~\ref{sec:checkpoints} gives the settings used in the benchmark comparisons.

\begin{table}[htbp]
\centering\small
\caption{Selected SDK defaults for detection, reflection, memory, and validation.}
\label{tab:hyper}
\begin{tabularx}{\linewidth}{@{}Xl@{}}
\toprule
Setting & Default \\
\midrule
Primary thresholds for task completion and coherence, $\tau_j$ & 0.5 each \\
History window $w$; stall range $g$; regression drop $d$ & 5; 0.02; 0.15 \\
Cooldown between repeated failure signals & 60 s \\
Trace visibility wait; evaluation timeout & 30 s; 120 s \\
Checkpoint deadline and additional shell calls & 60 s; 8 calls \\
Active notes and individual rule size & 8 KiB each \\
Working rule corpus & 256 files; 512 KiB total \\
Shell output per call and per execution & 12 KiB; 96 KiB \\
Minimum number of distinct paired validation cases & 3 \\
Required mean improvement $\eta$; regression tolerance $\epsilon$ & 0.05; 0.02 \\
Replay deadline & 120 s \\
\bottomrule
\end{tabularx}
\end{table}

Both SDKs provide native integrations for LangChain, LangGraph, DeepAgents, the OpenAI Agents SDK, and the Claude Agent SDK. Python also supports Google ADK and CrewAI, and TypeScript supports the Vercel AI SDK. Both languages expose a callback interface for custom agent loops. The persistent workspace relies on local filesystem locking and atomic replacement, and Python and TypeScript deployments use separate writable workspaces.

The following LangChain examples assume an existing PandaProbe client and tracing callback, supplied by the host application together with the agent options. Each invocation receives a fresh execution identifier, and a shared session identifier groups related invocations. In both examples, \texttt{cases} includes a protected success, and \texttt{replay} runs the assigned arm in fresh application state and returns independently verified outcomes for the configured metrics. Passing both to the constructor schedules validation when a proposal is created. Waiting for validation is a separate call, placed after the original task has released any resources that replay needs.

\paragraph{Python.}
The LangChain integration requires Python 3.10 or later and is installed with
\texttt{pip install "pandaprobe[reflect,langchain]"}.

\begin{lstlisting}[language=Python]
from uuid import uuid4
from langchain.agents import create_agent
from pandaprobe.reflect import Reflect

async def run_agent(client, agent_options, user_input, session_id,
                    tracing, cases, replay):
    async with Reflect(client, cases=cases, replay=replay) as reflect:
        agent = reflect.agent(create_agent, **agent_options)
        result = await reflect.run(
            agent, user_input,
            session_id=session_id,
            execution_id=uuid4().hex,
            config={"callbacks": [tracing]},
        )
        await reflect.settle_validation()
        return result
\end{lstlisting}

\paragraph{TypeScript.}
The native LangChain integration requires Node.js 22 or later. In addition to the application's LangChain packages, Reflect uses \texttt{pandaprobe}, \texttt{@everruns/bashkit@0.19.0}, and \texttt{fs-native-extensions@1.5.1}.

\begin{lstlisting}[language={}]
import { randomUUID } from "node:crypto";
import { createAgent } from "langchain";
import { Reflect as ReflectRuntime } from "pandaprobe/reflect";

async function runAgent(userInput: string, sessionId: string) {
  const reflect = new ReflectRuntime(client, { cases, replay });
  try {
    const agent = await reflect.agent(createAgent, {
      framework: "langchain",
      options: agentOptions,
      invokeOptions: { callbacks: [tracing] },
    });
    const result = await reflect.run(agent, userInput, {
      sessionId,
      executionId: randomUUID(),
    });
    await reflect.settleValidation();
    return result;
  } finally {
    await reflect.close();
  }
}
\end{lstlisting}

The SDK records evaluation, checkpoint, proposal, and validation outcomes separately. An application can therefore distinguish, for example, a completed task with insufficient evaluation evidence from a completed task whose proposed rule was tested and rejected. The versioned implementations are available in the
\href{https://github.com/chirpz-ai/pandaprobe-sdk/tree/5e4457171996eecd5b34e0779fb5678798f1eae2/libraries/python/src/pandaprobe/reflect}{Python}
and
\href{https://github.com/chirpz-ai/pandaprobe-sdk/tree/92d8c37fba00e87ac6f0104cd293990aa5d5e621/libraries/typescript/src/reflect}{TypeScript}
SDK repositories.

%%%%%%%%%%%%%%%%%%%%%%%%%%%%%%%%%%%%%%%%%%%%%%%%%%%%%5

\section{Experimental Setup}
\label{sec:setup}

We evaluate whether an agent completes tasks more reliably when it can learn from its failures and revise its own operating rules across executions. For each model and task set, we compare the benchmark's original agent harness (\emph{baseline}, $B$) with the same harness integrated with PandaProbe (\emph{PandaProbe}, $P$). Both conditions use the same model, task IDs, task-order seed, and number of trials, and each benchmark grades task outcomes under its own criteria. The comparison measures the effect of the complete integration: tracing, evaluation, reflection, and the rule gate described in Section~\ref{sec:validate}.

\subsection{Benchmarks and run coverage}

We evaluate three domains from $\tau^2$-bench \citep{barres2025tau} and one task set from Terminal-Bench \citep{merrill2026terminal}. In $\tau^2$-bench, the agent converses with a simulated user and calls domain-specific tools to complete airline, retail, or telecom tasks. For Terminal-Bench, we use Harbor to run the 10 containerized command-line tasks in \texttt{Terminal-Bench-sample@2.0}. Compute constraints limited coverage to this sample of the full 89-task benchmark.

We evaluate four open-weight models through Amazon Bedrock: \texttt{gpt-oss-20b}, \texttt{kimi-k2.5}, \texttt{nemotron-3-super-120b}, and \texttt{qwen3-32b}. Each configuration uses seed~1, four trials per task, and a limit of 100 agent turns per trial. Crossing four models with four task sets yields 16 paired comparisons (Table~\ref{tab:config}).

\begin{table}[htbp]
\centering\small
\caption{Benchmark coverage. Trial counts are per model and condition. Each row contributes one baseline--PandaProbe comparison for each of the four models.}
\label{tab:config}
\begin{tabular}{@{}llrrr@{}}
\toprule
Benchmark & Task set & Tasks & Trials per condition & Pairs \\
\midrule
$\tau^2$-bench & Airline & 50 & 200 & 4 \\
$\tau^2$-bench & Retail & 114 & 456 & 4 \\
$\tau^2$-bench & Telecom & 114 & 456 & 4 \\
Terminal-Bench & \texttt{sample@2.0} & 10 & 40 & 4 \\
\bottomrule
\end{tabular}
\end{table}

\subsection{Comparison conditions and task order}
\label{sec:arms}
\label{sec:continuous}

In the baseline condition, the agent uses the benchmark's original instructions, task tools, and execution environment, with PandaProbe tracing, reflection, and persistent rules disabled. In the PandaProbe condition, the same agent keeps its original instructions and task tools and additionally receives \texttt{reflect\_bash} with instructions for searching its working rules. Its executions are traced and evaluated on the PandaProbe platform. When the SDK's detection policy issues a failure notice, the agent inspects the evidence at a bounded reflection checkpoint and can propose a rule edit (Sections~\ref{sec:barrier}--\ref{sec:retrieval}). Edits that the benchmark integration accepts become part of the guidance that later executions can retrieve.

The PandaProbe condition operates throughout each task sequence rather than resetting between tasks. Each execution pins the rule revision accepted when it begins, so later executions can draw on guidance developed earlier in the run. Task order therefore determines which guidance is available for a given trial. With one task-order seed per configuration, we interpret changes over the course of a run descriptively.

\subsection{Rule validation in the benchmark integration}
\label{sec:validate}

The SDK's validator (Section~\ref{sec:paired}) requires matched control and candidate executions, independently verified outcomes, and at least one protected case. Supplying these would have required altering the benchmarks' task sequences and environments. To preserve each benchmark's original setup, the PandaProbe condition used SDK \texttt{v0.6.0} for tracing, failure detection, the reflection checkpoint, and proposals, and replaced the SDK validator with a gate in the benchmark integration. The gate drew on two sources of evidence.

Where the environment supported it, the integration replayed the triggering case with the candidate rule and compared the outcome with the evaluation scores recorded on the original execution. Other pending candidates were hidden during replay, and a replay in which the candidate rule did not surface was treated as inconclusive. Because the control was a historical execution, the two runs could also differ in previously accepted guidance, model sampling, and environment state, and the comparison included no protected case. The Terminal-Bench integration provided no replay environment.

Forward evidence compared the rate at which the detection policy flagged subsequent sessions. The integration used a forward window of three sessions and a gate window of ten evaluated updates. A forward check is not a matched trial. Subsequent sessions differ in their tasks as well as their rules, so a decline in flagged sessions may reflect a useful rule, an easier stretch of tasks, or both. A single proposal can also accumulate several pending checks before the gate reaches a decision. Forward evidence accounted for all Terminal-Bench decisions and most $\tau^2$-bench decisions (Section~\ref{sec:validation-results}).

The benchmark integration records each gate decision with the SDK's verdict labels: \emph{accepted}, \emph{rejected}, or \emph{pending}. An accepted rule becomes available to later executions, a rejected rule is excluded from the active guidance, and a pending check has not yet yielded a decision. Unlike the SDK validator, the gate reaches these verdicts from replay against recorded scores or from forward evidence rather than from matched, host-verified executions.

\subsection{Outcome measures and analysis}
\label{sec:estimators}

For a task set $T$, let $X^{(a)}_{t,i}\in\{0,1\}$ denote the benchmark's success verdict for task $t$ on trial $i$ under condition $a\in\{B,P\}$, and let $s^{(a)}_{t,i}\in[0,1]$ denote its graded score. We report first-trial success, success on every trial, and the mean graded score:
\begin{align}
\passone_{a} &= \frac{1}{|T|}\sum_{t\in T}X^{(a)}_{t,1}, \label{eq:pass1}\\
\passk_{a} &= \frac{1}{|T|}\sum_{t\in T}\prod_{i=1}^{k}X^{(a)}_{t,i},
\qquad
\bar{s}^{(a)} = \frac{1}{k|T|}\sum_{t\in T}\sum_{i=1}^{k}s^{(a)}_{t,i}. \label{eq:passk}
\end{align}

With $k=4$, a task contributes to $\passone$ if the agent succeeds on its first trial and to $\passk$ only if it succeeds on all four. The mean graded score retains partial credit where the benchmark awards it. Trials with recorded errors remain in the denominators and contribute their recorded verdicts and scores. We report differences between conditions within each model and task set.

\subsection{Reflect settings and reproducibility}
\label{sec:checkpoints}

The run manifests identify PandaProbe Python SDK \texttt{v0.6.0} and record the simulator and execution settings for each configuration. Detection and reflection used the defaults of this version (Table~\ref{tab:hyper}).

\paragraph{Failure detection.} Reflect monitored \texttt{task\_completion} and \texttt{coherence}, taking the lowest available score for each metric across an execution's traces. A completed execution triggered a notice when either score fell strictly below $0.5$. Across executions, a below-threshold score that dropped by at least $0.15$ from its preceding value signaled a regression. A below-threshold score also signaled a stall when it and the four preceding scores spanned a range of less than $0.02$. After a notice, \texttt{tool\_correctness} and \texttt{argument\_correctness} supplied diagnostic evidence.

\paragraph{Runtime budgets.} The SDK allowed 30 seconds for recorded traces to become visible and 120 seconds for each evaluation. The reflection checkpoint had a 60-second deadline and permitted up to eight additional tool calls. The working rule corpus was capped at 256 files and 512 KiB.

\paragraph{Rule decisions.} The SDK validator's thresholds in Table~\ref{tab:hyper} did not govern rule decisions in this study. The benchmark integration's gate (Section~\ref{sec:validate}) did.

%%%%%%%%%%%%%%%%%%%%%%%%%%%%%%%%%%%%%%%%%%%%%%%%%%%%%%

\section{Results and Discussion}
\label{sec:results}

Across all 16 model--task-set comparisons, PandaProbe achieved a higher mean benchmark score than the baseline and solved more tasks on all four trials. First-trial success improved in eight comparisons, remained unchanged in three, and declined in five. This section examines where the gains occurred, how the benchmark integration's gate decided on proposed rules, how performance evolved over each run, and how much additional time and model spend the integration required.

\subsection{Task performance and repeatability}
\label{sec:main}

Table~\ref{tab:headline} reports the three measures defined in Section~\ref{sec:estimators}. The largest gain in $\passk$ occurred on $\tau^2$-bench retail. With Kimi K2.5, the agent solved 9 of 114 tasks on all four trials under the baseline and 24 with PandaProbe, an increase from 7.9\% to 21.1\%. Over the same tasks, first-trial successes fell from 47 to 45. GPT-OSS 20B showed a similar pattern on airline: first-trial successes fell from 21 to 18 of 50, while the number of tasks solved on every trial rose from 10 to 16. The most consistent gain across configurations was therefore in the number of tasks the agent completed repeatedly, not in first-attempt success.

\begin{table}[H]
\centering\scriptsize
\setlength{\tabcolsep}{3pt}
\caption{Performance on the four task sets. B denotes the baseline and P denotes PandaProbe. The mean graded score $\bar{s}$ includes all trials. $\passone$ and $\passk$ use the benchmark's binary verdict for the first trial and for all four trials, respectively. $n$ is the number of tasks. Bold values indicate an improvement over the baseline.}
\label{tab:headline}
\begin{tabular*}{\linewidth}{@{\extracolsep{\fill}}llrcccccc@{}}
\toprule
 & & & \multicolumn{2}{c}{Score $\bar s$} &
 \multicolumn{2}{c}{$\passone$} & \multicolumn{2}{c}{$\passk$} \\
\cmidrule(lr){4-5}\cmidrule(lr){6-7}\cmidrule(l){8-9}
Benchmark & Model & $n$ & B & P & B & P & B & P \\
\midrule
\textbf{$\tau^2$ airline} & GPT-OSS 20B & 50 & $0.6100$ & $\mathbf{0.6375}$ & $0.4200$ & $0.3600$ & $0.2000$ & $\mathbf{0.3200}$ \\
 & Kimi K2.5 & 50 & $0.6650$ & $\mathbf{0.6750}$ & $0.4800$ & $0.4200$ & $0.2200$ & $\mathbf{0.2400}$ \\
 & Nemotron 120B & 50 & $0.6700$ & $\mathbf{0.6800}$ & $0.4200$ & $0.4200$ & $0.1000$ & $\mathbf{0.1400}$ \\
 & Qwen3 32B & 50 & $0.5075$ & $\mathbf{0.5375}$ & $0.1600$ & $\mathbf{0.2000}$ & $0.0200$ & $\mathbf{0.0600}$ \\
\midrule
\textbf{$\tau^2$ retail} & GPT-OSS 20B & 114 & $0.5011$ & $\mathbf{0.5461}$ & $0.2544$ & $\mathbf{0.3333}$ & $0.0702$ & $\mathbf{0.0789}$ \\
 & Kimi K2.5 & 114 & $0.6239$ & $\mathbf{0.6601}$ & $0.4123$ & $0.3947$ & $0.0789$ & $\mathbf{0.2105}$ \\
 & Nemotron 120B & 114 & $0.6557$ & $\mathbf{0.6657}$ & $0.4298$ & $\mathbf{0.4386}$ & $0.1404$ & $\mathbf{0.1491}$ \\
 & Qwen3 32B & 114 & $0.5154$ & $\mathbf{0.5252}$ & $0.2281$ & $\mathbf{0.2544}$ & $0.0351$ & $\mathbf{0.0789}$ \\
\midrule
\textbf{$\tau^2$ telecom} & GPT-OSS 20B & 114 & $0.2072$ & $\mathbf{0.2171}$ & $0.2105$ & $0.1842$ & $0.0351$ & $\mathbf{0.0439}$ \\
 & Kimi K2.5 & 114 & $0.2292$ & $\mathbf{0.2392}$ & $0.2105$ & $\mathbf{0.2193}$ & $0.0351$ & $\mathbf{0.0439}$ \\
 & Nemotron 120B & 114 & $0.1469$ & $\mathbf{0.1569}$ & $0.1053$ & $\mathbf{0.1140}$ & $0.0000$ & $\mathbf{0.0088}$ \\
 & Qwen3 32B & 114 & $0.1162$ & $\mathbf{0.1262}$ & $0.1316$ & $0.0965$ & $0.0000$ & $\mathbf{0.0175}$ \\
\midrule
\textbf{Terminal-Bench} & GPT-OSS 20B & 10 & $0.2360$ & $\mathbf{0.3148}$ & $0.2000$ & $0.2000$ & $0.0000$ & $\mathbf{0.1000}$ \\
 & Kimi K2.5 & 10 & $0.5114$ & $\mathbf{0.5214}$ & $0.4000$ & $\mathbf{0.5000}$ & $0.3000$ & $\mathbf{0.4000}$ \\
 & Nemotron 120B & 10 & $0.2890$ & $\mathbf{0.2990}$ & $0.2000$ & $0.2000$ & $0.1000$ & $\mathbf{0.2000}$ \\
 & Qwen3 32B & 10 & $0.1083$ & $\mathbf{0.1542}$ & $0.0000$ & $\mathbf{0.2000}$ & $0.0000$ & $\mathbf{0.1000}$ \\
\bottomrule
\end{tabular*}
\end{table}

The largest mean-score gain occurred on the Terminal-Bench sample, where GPT-OSS 20B improved from 0.2360 to 0.3148, a 33.4\% relative increase. Each of the four models solved one additional Terminal-Bench task on all four trials. Because the sample contains ten tasks, that single task accounts for the full ten-percentage-point increase in each model's $\passk$. On telecom, the corresponding gains amounted to one or two additional tasks out of 114. These counts give the scale of the improvements under the single task order used in the study.

\subsection{Gate evidence and rule decisions}
\label{sec:validation-results}

A failure notice gives the agent an opportunity to propose a change to its working rules. Under the SDK validator, publication would require matched, host-verified executions that include a protected case (Section~\ref{sec:paired}). In this study, the benchmark integration's gate decided instead, using replay against recorded scores or forward evidence from subsequent sessions (Section~\ref{sec:validate}). The counts below therefore describe the gate's decisions, recorded with the SDK's verdict labels.

Across the 16 PandaProbe runs, the integration recorded 26{,}161 gate events with an identified evidence source. Of these, 350 used replay and 25{,}811 (98.7\%) used forward checks (Table~\ref{tab:validation}). The forward events comprised 4{,}209 acceptances, 5{,}496 rejections, and 16{,}106 pending checks. A single proposal could accumulate several pending checks. Forward checks contributed events in every run and produced every decision on Terminal-Bench.

\begin{table}[H]
\centering\scriptsize
\setlength{\tabcolsep}{2.5pt}
\caption{Gate events in each benchmark run. F and R count forward-check and replay events, respectively. Accept, reject, and pending partition F. Each pending check counts once, even when the same proposal was checked before. The final columns give PandaProbe minus baseline differences from Table~\ref{tab:headline}, rounded to three decimals.}
\label{tab:validation}
\begin{tabular*}{\linewidth}{@{\extracolsep{\fill}}llrrrrrcc@{}}
\toprule
Benchmark & Model & Forward \% & F/R & Accept & Reject & Pending &
$\Delta\bar s$ & $\Delta\passk$ \\
\midrule
\textbf{$\tau^2$ airline} & GPT-OSS & 99.6\% & 255/1 & 80 & 97 & 78 & $+0.028$ & $+0.120$ \\
 & Kimi & 100.0\% & 560/0 & 142 & 166 & 252 & $+0.010$ & $+0.020$ \\
 & Nemotron & 90.7\% & 621/64 & 49 & 292 & 280 & $+0.010$ & $+0.040$ \\
 & Qwen & 98.8\% & 1050/13 & 292 & 430 & 328 & $+0.030$ & $+0.040$ \\
\midrule
\textbf{$\tau^2$ retail} & GPT-OSS & 99.6\% & 1195/5 & 336 & 455 & 404 & $+0.045$ & $+0.009$ \\
 & Kimi & 99.1\% & 931/8 & 241 & 210 & 480 & $+0.036$ & $+0.132$ \\
 & Nemotron & 95.0\% & 1305/68 & 224 & 528 & 553 & $+0.010$ & $+0.009$ \\
 & Qwen & 99.5\% & 2791/14 & 738 & 944 & 1109 & $+0.010$ & $+0.044$ \\
\midrule
\textbf{$\tau^2$ telecom} & GPT-OSS & 99.7\% & 1038/3 & 290 & 250 & 498 & $+0.010$ & $+0.009$ \\
 & Kimi & 99.3\% & 1670/12 & 431 & 440 & 799 & $+0.010$ & $+0.009$ \\
 & Nemotron & 94.8\% & 1826/100 & 310 & 672 & 844 & $+0.010$ & $+0.009$ \\
 & Qwen & 98.2\% & 3436/62 & 829 & 1001 & 1606 & $+0.010$ & $+0.018$ \\
\midrule
\textbf{Terminal-Bench} & GPT-OSS & 100.0\% & 1418/0 & 45 & 6 & 1367 & $+0.079$ & $+0.100$ \\
 & Kimi & 100.0\% & 2123/0 & 56 & 1 & 2066 & $+0.010$ & $+0.100$ \\
 & Nemotron & 100.0\% & 4258/0 & 95 & 0 & 4163 & $+0.010$ & $+0.100$ \\
 & Qwen & 100.0\% & 1334/0 & 51 & 4 & 1279 & $+0.046$ & $+0.100$ \\
\bottomrule
\end{tabular*}
\end{table}

Replay was attempted more often than its share of decisions suggests. The integration logged 5{,}021 replay attempts and 14{,}861 replay case events, and an inconclusive replay could fall through to forward assessment. Thirteen of the 16 run journals break down decisions by recorded reason, covering 170 replay events and 21{,}010 forward events. Of their 50 replay acceptances, 32 cited tool correctness or argument correctness. Of their 120 replay rejections, 90 cited a regression and 30 cited no improvement on the triggering case (Table~\ref{tab:replay-decisions}).

\begin{table}[H]
\centering\small
\caption{Recorded reasons for replay decisions in the 13 journals with this breakdown. Acceptance rows give the metric named in the decision. Rejection rows give the recorded reason: a regression as defined in Algorithm~\ref{alg:validate}, applied to the replayed case, or no improvement on the triggering case. Percentages are calculated within each decision category. All replay decisions came from $\tau^2$-bench.}
\label{tab:replay-decisions}
\begin{tabular*}{\linewidth}{@{\extracolsep{\fill}}lrrl@{}}
\toprule
Decision basis & Count & Share & Decision \\
\midrule
\texttt{tool\_correctness} & 19 & 38\% & \multirow{5}{*}{\textbf{Accept (50)}} \\
\texttt{argument\_correctness} & 13 & 26\% &  \\
\texttt{task\_completion} & 12 & 24\% &  \\
\texttt{outcome\_correct} & 5 & 10\% &  \\
\texttt{coherence} & 1 & 2\% &  \\
\midrule
Regression & 90 & 75\% & \multirow{2}{*}{\textbf{Reject (120)}} \\
No improvement on triggering case & 30 & 25\% &  \\
\bottomrule
\end{tabular*}
\end{table}

At the level of proposals, the integration recorded 10{,}109 proposed rules across all runs, of which 4{,}322 were accepted and 5{,}733 rejected (Table~\ref{tab:lifecycle}). Acceptances accounted for 43.0\% of the 10{,}055 proposals with a recorded decision. Because nearly all gate events used forward evidence, this rate characterizes the benchmark gate, not the SDK validator, whose acceptance would require matched outcomes on the same cases.

\begin{table}[H]
\centering\small
\setlength{\tabcolsep}{3pt}
\caption{Proposed rules and gate decisions across the 16 PandaProbe runs. Each proposal is counted once by its recorded decision. The acceptance rate is the fraction of accepted proposals among those recorded as accepted or rejected. All Terminal-Bench decisions used forward evidence.}
\label{tab:lifecycle}
\begin{tabular*}{\linewidth}{@{\extracolsep{\fill}}llrrrr@{}}
\toprule
Benchmark & Model & Proposed & Accepted & Rejected & Accept. rate \\
\midrule
\textbf{$\tau^2$ airline} & GPT-OSS 20B & 182 & 81 & 97 & 0.46 \\
 & Kimi K2.5 & 308 & 142 & 166 & 0.46 \\
 & Nemotron 120B & 406 & 75 & 330 & 0.19 \\
 & Qwen3 32B & 748 & 297 & 438 & 0.40 \\
\midrule
\textbf{$\tau^2$ retail} & GPT-OSS 20B & 797 & 338 & 458 & 0.42 \\
 & Kimi K2.5 & 460 & 245 & 214 & 0.53 \\
 & Nemotron 120B & 822 & 251 & 569 & 0.31 \\
 & Qwen3 32B & 1696 & 741 & 955 & 0.44 \\
\midrule
\textbf{$\tau^2$ telecom} & GPT-OSS 20B & 546 & 291 & 252 & 0.54 \\
 & Kimi K2.5 & 886 & 435 & 448 & 0.49 \\
 & Nemotron 120B & 1086 & 342 & 740 & 0.32 \\
 & Qwen3 32B & 1902 & 837 & 1055 & 0.44 \\
\midrule
\textbf{Terminal-Bench} & GPT-OSS 20B & 53 & 45 & 6 & 0.88 \\
 & Kimi K2.5 & 57 & 56 & 1 & 0.98 \\
 & Nemotron 120B & 98 & 95 & 0 & 1.00 \\
 & Qwen3 32B & 62 & 51 & 4 & 0.93 \\
\midrule
Total (16 runs) & & 10109 & 4322 & 5733 & 0.43 \\
\bottomrule
\end{tabular*}
\end{table}

\subsection{Rule availability and performance across a run}
\label{sec:dynamics}

Accepted rules become available for retrieval in later executions, but whether a rule affects a particular task depends on its relevance and on whether the agent retrieves and applies it. Table~\ref{tab:dynamics} sets the integration's recorded rule counts beside the baseline--PandaProbe score differences as each task sequence progresses. The mean recorded count was higher in the final quartile than in the first for all 12 $\tau^2$-bench runs and lower in the final quartile for all four Terminal-Bench runs.

\begin{table}[H]
\centering\scriptsize
\setlength{\tabcolsep}{2.8pt}
\caption{Performance by position in the recorded task sequence. Q1--Q4 give the mean paired score difference (PandaProbe minus baseline) by quartile. The Rules column gives the benchmark integration's mean recorded rule count in the first and fourth quartiles. This count is not the number of working rule files, which the SDK caps at 256. Slopes are in $10^{-3}$ score units per task. Parentheses give two-sided permutation $p$-values from 5{,}000 shuffles. A dash indicates an unreported test.}
\label{tab:dynamics}
\begin{tabular*}{\linewidth}{@{\extracolsep{\fill}}llrrrrcc@{}}
\toprule
Benchmark & Model & Q1 & Q2 & Q3 & Q4 & Rules & Slope ($p$) \\
\midrule
\textbf{$\tau^2$ airline} & GPT-OSS & $+0.037$ & $+0.051$ & $-0.001$ & $+0.020$ & 16$\to$76 & $-0.68$ (0.768) \\
 & Kimi & $+0.019$ & $-0.004$ & $+0.019$ & $+0.006$ & 18$\to$131 & $+0.34$ (0.854) \\
 & Nemotron & $+0.067$ & $+0.008$ & $-0.058$ & $+0.019$ & 9$\to$68 & $-1.45$ (0.460) \\
 & Qwen & $-0.038$ & $+0.031$ & $+0.048$ & $+0.083$ & 42$\to$256 & $+2.73$ (0.067) \\
\midrule
\textbf{$\tau^2$ retail} & GPT-OSS & $+0.094$ & $+0.128$ & $-0.010$ & $-0.037$ & 44$\to$303 & $-1.79$ (0.005) \\
 & Kimi & $+0.022$ & $+0.049$ & $+0.060$ & $+0.013$ & 34$\to$219 & $+0.10$ (0.863) \\
 & Nemotron & $+0.053$ & $+0.026$ & $-0.046$ & $+0.003$ & 32$\to$228 & $-0.78$ (---) \\
 & Qwen & $+0.038$ & $+0.044$ & $-0.035$ & $-0.010$ & 98$\to$646 & $-0.56$ (0.297) \\
\midrule
\textbf{$\tau^2$ telecom} & GPT-OSS & $+0.043$ & $+0.049$ & $+0.069$ & $-0.125$ & 51$\to$259 & $-1.35$ (0.036) \\
 & Kimi & $+0.021$ & $+0.022$ & $+0.014$ & $-0.018$ & 62$\to$385 & $-0.43$ (---) \\
 & Nemotron & $+0.051$ & $+0.022$ & $-0.027$ & $-0.006$ & 54$\to$333 & $-0.78$ (---) \\
 & Qwen & $+0.025$ & $+0.021$ & $-0.066$ & $+0.061$ & 122$\to$764 & $+0.04$ (0.943) \\
\midrule
\textbf{Terminal-Bench} & GPT-OSS & $+0.227$ & $+0.075$ & $-0.008$ & $-0.050$ & 20$\to$18 & $-23.28$ (0.625) \\
 & Kimi & $+0.089$ & $-0.059$ & $+0.066$ & $-0.059$ & 36$\to$26 & $-0.69$ (0.982) \\
 & Nemotron & $+0.219$ & $-0.151$ & $+0.037$ & $-0.088$ & 46$\to$45 & $-18.39$ (0.641) \\
 & Qwen & $-0.093$ & $+0.094$ & $-0.010$ & $+0.240$ & 26$\to$25 & $+38.64$ (0.041) \\
\bottomrule
\end{tabular*}
\end{table}

The score differences followed no common trajectory. On airline, the Qwen3 32B difference rose from $-0.038$ in the first quartile to $+0.083$ in the fourth. On retail, the GPT-OSS 20B difference fell from $+0.094$ to $-0.037$ even as its recorded rule count rose from 44 to 303, with a fitted slope of $-1.79\times10^{-3}$ score units per task (permutation $p=0.005$). The permutation tests describe the ordering of the observed task-level differences. With one task order, task difficulty and exposure to accumulated guidance vary together, which limits attribution of any trend to rule use.

\subsection{Runtime activity and cost}
\label{sec:telemetry}

The integration recorded several evaluation observations and failure signals within a trial (Tables~\ref{tab:telemetry} and~\ref{tab:telemetry-b}). Across runs, the median number of observations per session--metric series ranged from 6 to 27. Telecom had the highest pooled regression share: 7{,}147 of its 9{,}403 \texttt{below\_threshold} and \texttt{regression} signals (76.0\%) were regressions, and \texttt{stalled} signals were rare in every run. These counts describe how often the detector fired. Task success is measured separately by the benchmark grader.

\begin{table}[H]
\centering\small
\setlength{\tabcolsep}{3pt}
\caption{Scored trials and failure signals by run. Columns count the SDK signals defined in Section~\ref{sec:detect}: \texttt{below\_threshold}, \texttt{regression}, and \texttt{stalled}. Regression share is the number of \texttt{regression} signals divided by the combined count of \texttt{below\_threshold} and \texttt{regression} signals.}
\label{tab:telemetry}
\begin{tabular*}{\linewidth}{@{\extracolsep{\fill}}llrrrrr@{}}
\toprule
Benchmark & Model & Trials & Below threshold & Regression & Stalled & Regression share \\
\midrule
\textbf{$\tau^2$ airline} & GPT-OSS & 200 & 159 & 195 & 7 & 0.55 \\
 & Kimi & 200 & 371 & 504 & 13 & 0.58 \\
 & Nemotron & 200 & 419 & 618 & 15 & 0.60 \\
 & Qwen & 200 & 282 & 619 & 23 & 0.69 \\
\midrule
\textbf{$\tau^2$ retail} & GPT-OSS & 456 & 695 & 996 & 18 & 0.59 \\
 & Kimi & 456 & 1009 & 897 & 31 & 0.47 \\
 & Nemotron & 456 & 879 & 1203 & 33 & 0.58 \\
 & Qwen & 456 & 803 & 1285 & 48 & 0.62 \\
\midrule
\textbf{$\tau^2$ telecom} & GPT-OSS & 456 & 362 & 1723 & 10 & 0.83 \\
 & Kimi & 456 & 683 & 1500 & 34 & 0.69 \\
 & Nemotron & 456 & 697 & 1693 & 36 & 0.71 \\
 & Qwen & 456 & 514 & 2231 & 66 & 0.81 \\
\midrule
\textbf{Terminal-Bench} & GPT-OSS & 40 & 56 & 55 & 0 & 0.50 \\
 & Kimi & 40 & 93 & 73 & 0 & 0.44 \\
 & Nemotron & 40 & 146 & 106 & 1 & 0.42 \\
 & Qwen & 40 & 15 & 58 & 0 & 0.79 \\
\bottomrule
\end{tabular*}
\end{table}

\begin{table}[H]
\centering\small
\setlength{\tabcolsep}{3pt}
\caption{Runtime activity recorded by the benchmark integration. Columns give gate breaches per scored trial, the median observation count per session--metric series, and logged reflection episodes. A trial can contain several notices or episodes.}
\label{tab:telemetry-b}
\begin{tabular*}{\linewidth}{@{\extracolsep{\fill}}llrrr@{}}
\toprule
Benchmark & Model & Gate/trial & Samples/series & Reflection episodes \\
\midrule
\textbf{$\tau^2$ airline} & GPT-OSS & 0.005 & 6.0 & 356 \\
 & Kimi & 0.005 & 11.0 & 861 \\
 & Nemotron & 0.015 & 14.0 & 1038 \\
 & Qwen & 0.015 & 12.0 & 918 \\
\midrule
\textbf{$\tau^2$ retail} & GPT-OSS & 0.013 & 12.0 & 1689 \\
 & Kimi & 0.011 & 12.0 & 1887 \\
 & Nemotron & 0.014 & 13.0 & 2127 \\
 & Qwen & 0.013 & 13.0 & 2128 \\
\midrule
\textbf{$\tau^2$ telecom} & GPT-OSS & 0.015 & 15.0 & 2082 \\
 & Kimi & 0.018 & 14.0 & 2180 \\
 & Nemotron & 0.022 & 15.0 & 2401 \\
 & Qwen & 0.042 & 18.0 & 2788 \\
\midrule
\textbf{Terminal-Bench} & GPT-OSS & 0.414 & 13.5 & 110 \\
 & Kimi & 0.056 & 24.5 & 161 \\
 & Nemotron & 0.167 & 27.0 & 246 \\
 & Qwen & 0.432 & 7.5 & 73 \\
\bottomrule
\end{tabular*}
\end{table}

The additional runtime work appeared in both model spend and elapsed time (Tables~\ref{tab:cost} and~\ref{tab:cost-b}). Summed across runs, model calls during task execution cost \$193.84 for the baseline and \$177.79 for PandaProbe. The integration attributed a further \$367.70 to reflection and rule validation, bringing PandaProbe's reported model spend to \$545.49, or $2.81\times$ the baseline. These totals exclude simulator and infrastructure charges.

\begin{table}[H]
\centering\scriptsize
\setlength{\tabcolsep}{3pt}
\caption{Token use and agent turns during task execution. Tokens per turn include input and output tokens. Arrows give baseline and PandaProbe values, in that order. Ratios divide PandaProbe by baseline, and turn differences give PandaProbe minus baseline. Values are rounded independently.}
\label{tab:cost}
\begin{tabular*}{\linewidth}{@{\extracolsep{\fill}}llcccc@{}}
\toprule
 & & \multicolumn{2}{c}{Tokens/turn} & \multicolumn{2}{c}{Turns/trial} \\
\cmidrule(lr){3-4}\cmidrule(l){5-6}
Benchmark & Model & B$\to$P & Ratio & B$\to$P & $\Delta$ \\
\midrule
\textbf{$\tau^2$ airline} & GPT-OSS & $4{,}716\to4{,}145$ & $0.88\times$ & $10.4\to7.7$ & $-2.7$ \\
 & Kimi & $6{,}472\to6{,}436$ & $0.99\times$ & $15.8\to15.8$ & $+0.0$ \\
 & Nemotron & $10{,}880\to11{,}369$ & $1.04\times$ & $19.1\to18.8$ & $-0.3$ \\
 & Qwen & $7{,}201\to7{,}851$ & $1.09\times$ & $16.4\to17.2$ & $+0.7$ \\
\midrule
\textbf{$\tau^2$ retail} & GPT-OSS & $5{,}518\to5{,}743$ & $1.04\times$ & $15.3\to15.5$ & $+0.2$ \\
 & Kimi & $6{,}156\to6{,}256$ & $1.02\times$ & $16.8\to15.7$ & $-1.1$ \\
 & Nemotron & $9{,}840\to10{,}261$ & $1.04\times$ & $17.0\to17.0$ & $+0.0$ \\
 & Qwen & $7{,}135\to7{,}655$ & $1.07\times$ & $16.8\to17.4$ & $+0.6$ \\
\midrule
\textbf{$\tau^2$ telecom} & GPT-OSS & $8{,}475\to8{,}840$ & $1.04\times$ & $18.2\to21.2$ & $+2.9$ \\
 & Kimi & $9{,}013\to9{,}240$ & $1.03\times$ & $19.4\to19.1$ & $-0.3$ \\
 & Nemotron & $13{,}575\to14{,}186$ & $1.05\times$ & $24.0\to24.0$ & $+0.0$ \\
 & Qwen & $8{,}850\to9{,}268$ & $1.05\times$ & $24.0\to20.5$ & $-3.5$ \\
\midrule
\textbf{Terminal-Bench} & GPT-OSS & $7{,}408\to7{,}584$ & $1.02\times$ & $16.5\to9.1$ & $-7.4$ \\
 & Kimi & $15{,}240\to12{,}860$ & $0.84\times$ & $37.9\to9.1$ & $-28.8$ \\
 & Nemotron & $20{,}202\to14{,}943$ & $0.74\times$ & $47.9\to6.8$ & $-41.0$ \\
 & Qwen & $7{,}950\to6{,}489$ & $0.82\times$ & $12.9\to8.0$ & $-4.9$ \\
\midrule
Mean (16 pairs) & & -- & $0.99\times$ & -- & -- \\
\bottomrule
\end{tabular*}
\end{table}

\begin{table}[H]
\centering\scriptsize
\setlength{\tabcolsep}{3pt}
\caption{Model spend and elapsed time for each comparison. Execution spend covers agent calls during the task. Reflection spend is the additional amount the integration attributed to reflection and rule validation. Arrows give baseline and PandaProbe values. Elapsed time is the median per trial in seconds. Costs are in US dollars and exclude simulator and infrastructure charges.}
\label{tab:cost-b}
\begin{tabular*}{\linewidth}{@{\extracolsep{\fill}}llccc@{}}
\toprule
Benchmark & Model & Execution USD B$\to$P & Reflection USD & Time/trial B$\to$P (s) \\
\midrule
\textbf{$\tau^2$ airline} & GPT-OSS & $0.86\to0.57$ & $0.95$ & $90\to171$ \\
 & Kimi & $13.02\to12.92$ & $39.80$ & $52\to461$ \\
 & Nemotron & $6.68\to6.86$ & $24.16$ & $68\to494$ \\
 & Qwen & $3.65\to4.16$ & $4.39$ & $36\to366$ \\
\midrule
\textbf{$\tau^2$ retail} & GPT-OSS & $3.00\to3.16$ & $4.57$ & $75\to343$ \\
 & Kimi & $29.94\to28.48$ & $131.79$ & $59\to479$ \\
 & Nemotron & $12.21\to12.69$ & $32.39$ & $53\to411$ \\
 & Qwen & $8.42\to9.31$ & $9.70$ & $37\to479$ \\
\midrule
\textbf{$\tau^2$ telecom} & GPT-OSS & $5.41\to6.48$ & $4.91$ & $105\to517$ \\
 & Kimi & $50.39\to50.89$ & $60.20$ & $104\to807$ \\
 & Nemotron & $23.89\to24.78$ & $32.11$ & $115\to825$ \\
 & Qwen & $14.87\to13.33$ & $13.37$ & $74\to680$ \\
\midrule
\textbf{Terminal-Bench} & GPT-OSS & $0.43\to0.23$ & $0.25$ & $235\to521$ \\
 & Kimi & $14.49\to2.98$ & $4.52$ & $376\to704$ \\
 & Nemotron & $5.95\to0.63$ & $4.23$ & $302\to811$ \\
 & Qwen & $0.63\to0.32$ & $0.36$ & $113\to238$ \\
\midrule
Total (16 pairs) & & $193.84\to177.79$ & $367.70$ & -- \\
\bottomrule
\end{tabular*}
\end{table}

Averaged equally across the 16 comparisons, the PandaProbe-to-baseline ratio of tokens per agent turn during task execution was $0.99$. Median elapsed time per trial increased in every comparison, and the median of the 16 run-level time ratios was $7.22$. Taken together, the runs show a gain in four-trial reliability across all evaluated configurations, at the cost of substantial additional model spend and elapsed time. The comparison measures the combined effect of the integration under the recorded task order and leaves open how much of the gain came from any individual rule or stage of the loop.

\subsection{Limitations}
\label{sec:limitations}

We evaluated four open-weight models on three $\tau^2$-bench domains and a 10-task Terminal-Bench sample. On Terminal-Bench, each model's ten-percentage-point gain in $\passk$ corresponds to one additional task solved on all four trials. Across all 16 comparisons $\passk$ improved, while first-trial success declined in five. The evidence is therefore strongest for repeatability over the four observed trials. Generalization to larger task sets and production workloads remains open.

Each configuration used a single task order. Because guidance persisted across executions, a task's position determined which rules were available when the agent encountered it, which makes it difficult to separate the effect of accumulated guidance from variation in task difficulty. Attribution is also limited at the level of an individual rule. Forward checks accounted for 98.7\% of gate events, including repeated pending checks on the same proposal, and a decline in the fraction of flagged sessions may reflect a useful rule, an easier sequence of subsequent tasks, or both.

Rule decisions came from the benchmark integration's gate, whose replay compared against recorded scores without a protected case and whose forward checks compared flag rates across different tasks. The results therefore characterize PandaProbe's tracing, evaluation, and reflection combined with that gate. Evaluating the same loop under matched, host-verified validation remains future work. The gate's metrics also covered task and tool-use behavior only, with no independent measure of harm or constraint violations.

The reliability gains came with higher model spend and longer execution times. Total model spend with PandaProbe was $2.81\times$ the baseline, excluding simulator and infrastructure charges. Median trial time increased in every comparison, with a median slowdown of $7.22\times$ across the 16 run pairs. The practical value of this trade-off depends on the cost of a failed task and on how often accepted guidance benefits later executions.

%%%%%%%%%%%%%%%%%%%%%%%%%%%%%%%%%%%%%%%%%%%%%%%%%%%%%%%

\section{Conclusion}
\label{sec:conclusion}

PandaProbe connects tracing, evaluation, and reflection so that an agent can learn from its failures across executions. When an evaluation flags a failure, the same agent examines the trace of its actions and can propose a change to its operating rules, but it cannot approve that change: the SDK publishes a revision only after matched, host-verified executions show that it corrects the failure without breaking behavior the agent already handles. Accepted rules remain available to later executions and can be revised again when new failures expose their limits, giving the agent a mechanism for recursive self-improvement that refines its guidance, and through it its behavior, without changing model weights. Across four open-weight models, three $\tau^2$-bench domains, and a 10-task Terminal-Bench sample, PandaProbe achieved a higher mean benchmark score and a higher $\mathrm{pass}^{4}$ than the baseline in all 16 comparisons, with the largest gains in how many tasks the agent solved on every trial. First-trial success improved in only half of the comparisons, so the clearest effect of PandaProbe was on how consistently the agent completed tasks rather than on whether it succeeded at the first attempt. These results characterize the complete integration under one task order, with rule decisions made by a benchmark gate that relied mainly on forward evidence, which limits attribution to individual rules. The gains also came at a cost of $2.81\times$ the baseline's reported model spend and a median trial-time ratio of $7.22$.

\break
\begingroup
\small
\setlength{\bibsep}{1pt}
\bibliographystyle{plainnat}
\bibliography{references}
\endgroup

\end{document}